# Wind2Damage: Physics-Informed Dual-Task Learning for Pre-Landfall Prediction of Hurricane Wind-Induced Building Damage

Bo Li[1], Junwei Ma[1, 2, *], Samuel Brody[3], Xiangpeng Li[1, 4], Ali Mostafavi[1]

[1] Urban Resilience.AI Lab, Zachry Department of Civil and Environmental Engineering, Texas A&M University, College Station, Texas, United States.

[2] Resilitix Intelligence LLC, Houston, Texas, United States.

[3] College of Marine Sciences & Maritime Studies, Texas A&M University at Galveston, Galveston, Texas, United States.

[4] School of Safety Science and Emergency Management, Wuhan University of Technology, Wuhan, Hubei, China.

* Corresponding author: Junwei Ma, jwma@tamu.edu, junwei@resilitix.ai

## Abstract

Hurricane wind damage can affect large areas rapidly, requiring pre-landfall estimates of damage magnitude and spatial priorities. Physics-based models often require detailed building information unavailable at regional scale, while data-driven models may learn event-specific patterns from limited, heterogeneous observations. Moreover, spatial priorities are typically derived from absolute damage estimates without optimizing severity ranking. We develop Wind2Damage, a lightweight physics-informed dual-task framework for pre-landfall damage prediction. It integrates a shared wind-damage physics backbone with two task-specific heads: absolute damage estimation head through residual learning and relative-severity ranking head through pairwise optimization. Developed using three historical hurricanes and evaluated on Hurricane Ida, the absolute head reduced deviance by 14.1–27.7% relative to baseline models. The ranking head improved performance by 33.1–79.4% over four baseline models and identified the highest-priority 10% of cells, covering 42.7% of the severely damaged buildings. These complementary outputs can inform early damage-assessment planning and targeted spatial deployment.

## Keywords

Hurricane wind damage; Building damage prediction; Physics-informed machine learning; Cross-event generalization; Spatial prioritization; Pre-landfall prediction

# 1. Introduction

Hurricane winds can produce widespread building damage across large geographic areas, creating immediate demands for emergency response [1-3]. Before landfall, emergency agencies must make early decisions about damage-assessment planning, field reconnaissance, and resource allocation, often before the damages can be directly observed [4, 5]. Therefore, reliable pre-landfall building damage estimates are essential for anticipating response needs and identifying areas that may require early attention. However, it remains challenging to produce such estimates due to several constraints. Specifically, pre-landfall hurricane damage prediction needs to cover large affected areas within a short decision window, while detailed building-level structural information is rarely available consistently over the entire affected region [3, 6-8]. These constraints create a need for scalable prediction methods that can operate with readily available pre-event information and be applied rapidly over large hurricane footprints.

Hurricane wind-induced building damage prediction involves two distinct operational needs: estimating how much damage is expected and identifying where the most severe damage is likely to occur. Estimates of the overall damage burden can inform the scale of preparedness and response resources [9], while the predicted building damage hotspots help determine where limited assessment and response capacity should be directed first [10]. These needs correspond to two related but distinct prediction objectives. Absolute damage estimation focuses on reliable probabilities and damage magnitudes across the affected region [11]. Spatial prioritization concerns the relative ordering of locations within the same hurricane footprint, particularly the ability to distinguish the most severely affected areas [4]. Although both objectives describe the same underlying damage process, they emphasize different properties of the predicted damage field. A model that accurately estimates absolute damage may not be equally effective at ranking locations according to their relative severity.

Prior work on hurricane building-damage prediction has established two major modeling foundations: physics-based damage modeling and data-driven learning. Physics- and fragility-based approaches establish explicit relationships between wind intensity, structural characteristics, and damage, providing an engineering basis for estimating building response under different hazard levels [12, 13]. Their physically structured formulation offers interpretability and consistency, but regional applications often depend on predefined building classes, detailed structural attributes, and calibrated fragility relationships, which may not be consistently available over large affected areas. Data-driven approaches provide greater flexibility for incorporating building, exposure, socioeconomic, and geographic information into damage prediction [14, 15]. Machine-learning models can further capture nonlinear relationships among these variables that are difficult to encode in fixed engineering formulations [14]. However, many existing machine-learning studies rely on random or observation-level train-test splits of pooled multi-hurricane data, allowing observations from the same hurricanes to appear in both training and testing sets [16-18]. Such evaluation measures predictive performance within represented event domains but provides limited evidence of whether the learned relationships will generalize to a completely unseen hurricane. Physics-informed and hybrid learning provide a potential pathway for combining the strengths of these two modeling paradigms. By embedding physical relationships or constraints into data-driven models, these approaches can retain physically meaningful structure while allowing machine learning to capture contextual variations. Related methods have been increasingly explored in wind engineering and broader hurricane-risk modeling [19, 20], but their application to regional hurricane wind-induced building-damage prediction remains limited.

More importantly, current hurricane building-damage models are generally designed to estimate a single absolute quantity, such as damage loss, and the resulting predictions are often directly used to rank locations for spatial prioritization [21, 22]. This practice implicitly assumes that a learning objective optimized for accurate damage estimation will also produce an effective ordering of locations by relative severity. However, the two prediction needs emphasize different properties of the predicted damage field, and whether they are best served by the same learning objective has yet received adequate attention in hurricane building-damage prediction.

To address these challenges, this study develops Wind2Damage, a lightweight physics-informed dual-task framework for pre-landfall hurricane wind-damage prediction under unseen events (Figure 1). The framework uses a shared wind-damage relationship as a common physics backbone and introduces two task-specific learning components: the absolute head and the ranking head. The absolute head learns contextual corrections around the physical backbone to estimate expected damage counts, while the ranking head uses the same physical foundation to learn the relative severity ordering of locations within a hurricane event. Both tasks rely on a limited set of pre-event building-stock and contextual information that can be assembled at regional scale. Model development is conducted using Hurricanes Maria, Michael, and Laura, with Hurricane Ida excluded from model development phase and reserved for final evaluation as a completely unseen event.

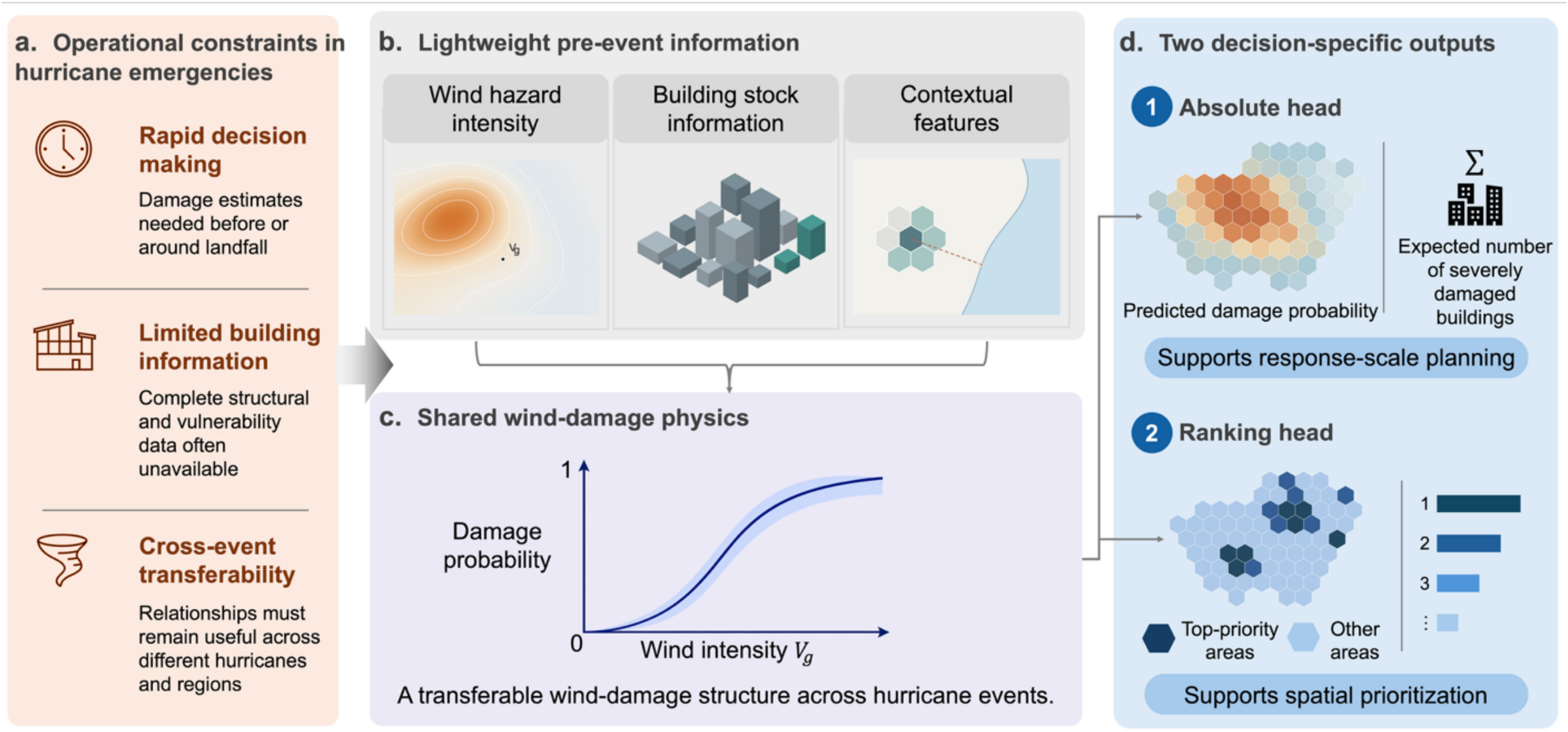

Figure 1. Conceptual framework of Wind2Damage for pre-landfall hurricane building damage prediction. (a) Operational constraints in hurricane emergencies. (b) Lightweight pre-landfall predictors. (c) Shared wind–damage physics. (d) Decision-specific outputs for absolute damage estimation and spatial prioritization.

This study advances hurricane building-damage prediction in three ways. First, it introduces a physics-informed cross-hurricane learning strategy that uses a shared wind–damage relationship to provide a common physical reference across events, while allowing data-driven learning to capture vulnerability and contextual variation. Second, it reframes hurricane damage prediction as a dual-task learning problem, with separate objectives for absolute damage estimation and within-event spatial prioritization built on a common physical representation. This formulation provides a coherent way to preserve a common representation of the underlying damage process while tailoring learning to the distinct information requirements of different decisions. Third, it adopts a strict source-development and unseen-event evaluation design, in which all model-selection and configuration decisions are made using the historical source hurricanes before performance is assessed on Hurricane Ida. The evaluation shows that the physics-informed absolute head improves absolute damage prediction and calibration relative to physics-only and data-driven alternatives, while the dedicated ranking head further improves the identification and ordering of the most severely affected locations. These results provide empirical support for combining a shared physical representation with task-specific learning for cross-hurricane damage prediction and spatial prioritization. More broadly, this study demonstrates a pathway for transforming limited historical disaster observations into transferable and decision-relevant predictions for unseen events, advancing the operational use of predictive modeling under the data and time constraints of disaster response.

The remainder of this paper is organized as follows. Section 2 reviews hurricane building damage modeling approaches and the distinct prediction requirements for absolute damage estimation and spatial prioritization. Section 3 presents the study data, the Wind2Damage framework, and the model development strategy. Section 4 reports the model selection results and independent evaluation on Hurricane Ida. Section 5 discusses the methodological and operational implications, limitations, and future research directions.

# 2. Related work

## 2.1. Physics- and fragility-based hurricane building-damage modeling

Physics-based and fragility-based approaches have provided the engineering foundation for hurricane building-damage assessment. Early probabilistic models represent building performance by linking wind intensity to component-level failure modes and subsequently combining these failures into building-level damage states. For example, Pinelli et al. (2004) developed a probabilistic residential damage model in which the occurrence of component damage modes is conditioned on wind speed and propagated to overall damage states through engineering simulation [23]. The HAZUS-MH hurricane methodology extended this engineering perspective to regional-scale assessment by estimating wind-induced damage through vulnerability relationships defined for different structural type and relevant component characteristics [24, 25]. Subsequent studies further refined hurricane fragility modeling by incorporating more detailed building characteristics. For example, Li and Ellingwood [26] developed probabilistic fragility models for light-frame residential buildings using detailed representations of structural and envelope-component resistance under hurricane wind loads. More recent studies have further incorporated building attributes and interactions between hazard conditions and structural characteristics to better represent differences in vulnerability across the building stock [13, 27, 28].

These developments have strengthened the ability of fragility-based models to represent differences in wind vulnerability across building types and structural configurations. By explicitly linking hazard intensity with physical characteristics of the building stock, such models provide an interpretable basis for estimating how damage susceptibility varies across structures and communities. However, applying these detailed fragility formulations at regional scale requires information on the physical characteristics of a large and heterogeneous building stock [29, 30]. Such information is not always available consistently across large affected regions. This limits the scalability of highly detailed physics- and fragility-based formulations for rapid regional damage assessment and creates a need for approaches that can make effective use of more broadly available information.

## 2.2. Data-driven hurricane damage prediction

Data-driven approaches have expanded hurricane damage prediction by allowing a broader range of hazard, building, vulnerability, and geographic information to be incorporated into statistical learning models. For example, Szczyrba, Zhang [31] used ensemble tree methods to examine the contribution of wind, flooding, landslide exposure, and community vulnerability to structural damage from Hurricane Maria. Klepac, Subgranon [32] extended this direction by combining building characteristics, hurricane hazard information, and geospatial variables from multiple hurricanes and comparing several machine-learning algorithms for building-level damage-state prediction. More recently, Leach and Paal [33] applied a random forest model to classify damage states for individual structures using structural characteristics and storm information. These studies demonstrate the flexibility of data-driven approaches in integrating heterogeneous information and learning complex relationships between hurricane hazards, building characteristics, and observed damage. Compared with predefined fragility formulations, machine-learning models can accommodate a broader range of contextual information and capture nonlinear interactions.

However, many existing studies evaluate predictive performance using random train-test splits of pooled multi-hurricane data, which can allow observations from the same hurricane to appear in both training and testing sets (e.g. [16-18]). Because observations within the same hurricane may be spatially and contextually correlated, random splitting can preserve similar patterns across the training and testing sets, allowing the model to benefit from event-specific relationships already seen during training. Such an evaluation can assess predictive performance on held-out observations from hurricanes represented during training, while leaving the model’s ability to generalize to a completely unseen hurricane untested. A recent review also identifies model validation and transferability across study domains as continuing challenges in data-driven hurricane risk modeling [34]. For pre-landfall damage prediction, damage observations from the target hurricane are unavailable when predictions are made. Therefore, it is essential that models trained on historical hurricanes can generalize to a completely unseen event.

## 2.3. Physics-informed learning for hazard and impact modeling

Physics-informed learning provides a connection between the engineering structure of physics-based models and the flexibility of data-driven approaches. These approaches incorporate prior physical knowledge into the learning process while retaining the ability to capture patterns not fully represented by the physical model [20, 35]. This combination has gained increasing attention in wind engineering and natural-hazard modeling, and existing studies have incorporated physical knowledge into learning in different forms [14, 36, 37]. One common approach introduces established physical relationships directly into the learning objective, allowing physical knowledge to constrain model training. For example, Snaiki and Wu [38] incorporated physics-based equations and semi-empirical formulations into the regularization of a deep-learning model to simulate tropical cyclone boundary-layer winds, and later extended this knowledge-enhanced formulation to extratropical-cyclone wind modeling [39]. Similarly, Hu and Li [40] embedded the governing equations of the tropical-cyclone boundary layer directly into the loss function of a machine-learning model for three-dimensional wind-field reconstruction. Another form of physics-informed learning uses a physics-based relationship as an initial baseline and relies on observational data to calibrate or learn departures from that baseline. For example, Hughes, Zhang [41] combined fragility curves for wind-induced utility-pole failures with tree-based machine-learning outage models, using the physics-based relationship as a baseline and observational information to calibrate local deviations. Xiong, Kong [19] fused physics-based structural performance models with machine learning, using the physical model to characterize seismic performance and the data-driven component to adapt fragility estimates to individual ground motions. Han and Semnani [42] incorporated outputs from physics-based slope-stability models into XGBoost model to improve regional landslide susceptibility prediction. These studies establish a useful methodological basis for integrating physical knowledge with data-driven learning. Despite the growing interest in physics-informed learning, inadequate efforts have examined how such integration can be used for regional hurricane building-damage prediction using observational data.

## 2.4. Damage estimation and spatial prioritization

Hurricane building-damage prediction has mainly focused on estimating absolute measures of damage magnitude or severity. Fragility-based studies estimate the probability of reaching or exceeding specified damage states or structural failure thresholds (e.g. [12, 13, 15, 23]), while classification-based approaches predict categorical building damage states from hazard, building, geospatial, or post-event imagery information (e.g. [32, 33, 43, 44]). Other formulations quantify damage as a continuous measurement, such as normalized damage ratios or component-level damage percentages (e.g. [3, 31]). At a broader risk-assessment level, hurricane impacts have also been quantified in economic terms, including repair costs, replacement costs, and insured losses (e.g. [6, 45]). Despite differences in representation, these prediction targets are primarily concerned with the magnitude of damage expected at a building or location.

Beyond estimating absolute damage magnitude, hurricane damage prediction also requires identifying which locations are relatively more severely affected. Existing studies typically support this need through spatially resolved damage estimates or maps, which reveal spatial variations in predicted damage and can inform emergency response and resource allocation [44, 46, 47]. However, the underlying models are still optimized for absolute damage estimation. As a result, their use for spatial prioritization implicitly assumes that models performing well in absolute estimation will also produce effective severity rankings. In fact, absolute estimation and ranking involve different optimization objectives on the model, and a model optimal for absolute damage estimation is not necessarily optimal for severity ranking. Despite this distinction, explicit optimization of within-event severity ranking has received limited attention in hurricane building-damage prediction.

## 2.5. Point of departure

Existing hurricane building-damage research has advanced through both physics-based and data-driven approaches, yet two challenges remain insufficiently addressed. Physics-based models provide an engineering representation of the wind–damage relationship, but its application at large scale often relies on detailed information about building characteristics, which may not be consistently available. In contrast, data-driven models offer greater flexibility for capturing heterogeneous building and contextual effects, while their ability of learned damage relationships to generalize beyond the hurricanes represented during model development remains an important challenge. Physics-informed learning provides a potential means of combining these complementary strengths, but its application to regional hurricane building-damage prediction using observational data remains limited. At the same time, existing prediction models have predominantly been developed for absolute damage estimation, even though spatial prioritization requires identifying the relative severity of affected locations. As discussed above, these two tasks involve different optimization objectives, and strong performance in absolute damage estimation does not necessarily translate into an effective severity ranking.

This study departs from existing work by addressing cross-hurricane generalization and decision-specific prediction within a unified framework. A shared wind–damage physics representation provides a common basis for learning across hurricanes, while machine-learning components account for contextual variation not fully represented by the physical relationship. Building on this shared representation, separate learning objectives are developed for absolute damage estimation and within-event severity ranking, allowing each prediction task to be optimized for its corresponding decision need. The framework is developed using multiple historical hurricanes and evaluated on a completely unseen hurricane to examine both prediction tasks under cross-event transfer.

## 3. Physics-informed dual-task framework and methodology

### 3.1. Overall framework

Building on the identified research gaps, this study develops Wind2Damage, a lightweight physics-informed dual-task framework for pre-landfall hurricane building-damage prediction under unseen events. The framework addresses two complementary prediction objectives: estimating the expected magnitude of severe building damage and identifying locations with higher relative damage severity for spatial prioritization. As illustrated in Figure 2, the framework establishes a shared wind–damage physics backbone that represents the general relationship between wind intensity and severe-damage probability, providing a common foundation for learning across hurricanes. Building on this fixed physical representation, two task-specific heads are developed to address the distinct prediction objectives. The absolute head combines the baseline wind–damage relationship with contextual residual learning to estimate cell-level damage probabilities and expected severe-damage counts. The ranking head incorporates the shared physical information into a pairwise learning formulation to identify differences in relative severity among locations within the same hurricane. Both heads use XGBoost-based learning with task-specific predictors and optimization objectives, allowing the framework to generate complementary information on damage magnitude and spatial priorities from pre-landfall inputs.

The framework operates at the spatial-cell level using information that can be assembled before landfall, including hurricane wind intensity, building exposure, and a limited set of vulnerability and contextual characteristics. The framework is designed for regional deployment without relying on post-event imagery or complete building-level structural inventories across the affected area. Model development is restricted to Hurricanes Maria, Michael, and Laura, which form the source domain, while Hurricane Ida is excluded from all development decisions and reserved for the final unseen-event evaluation.

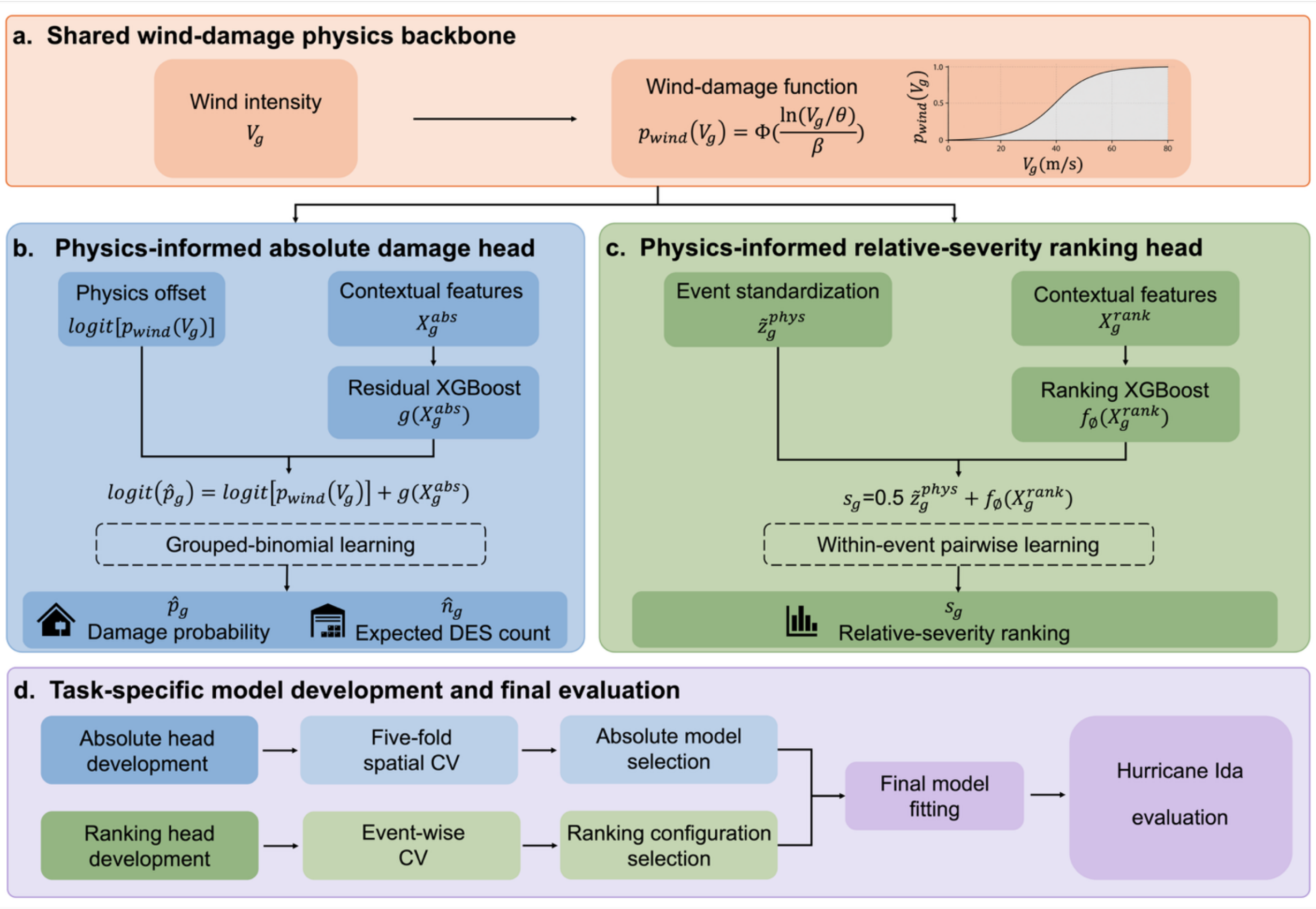

Figure 2. Model architecture and development strategy of Wind2Damage. (a) Shared wind–damage physics backbone. (b) Physics-informed absolute damage head. (c) Physics-informed relative-severity ranking head. (d) Task-specific model development and final evaluation on Hurricane Ida.

## 3.2. Study events and pre-event data

### 3.2.1. Hurricane wind-induced building damage

This study compiles hurricane wind-induced building-damage observations from Federal Emergency Management Agency (FEMA) geospatial damage-assessment products. Four hurricane events are included: Hurricane Maria, Hurricane Michael, Hurricane Laura, and Hurricane Ida. These events were selected because substantial wind-induced building damage were documented across the affected regions [48-51], and event-specific processing was further applied to reduce the potential influence of flooding and storm surge. Maria, Michael, and Laura are included in the FEMA Historical Geospatial Damage Assessment Database [52], while Ida is provided through the separate Hurricane Ida Final Damage Assessment product [53]. These products follow a compatible FEMA building-level damage classification scheme, although not all damage levels are present in every event. Destroyed (DES) is the severe-damage category consistently recorded across all four hurricanes and is used for following analysis. To focus the analysis on wind-induced damage, we only retained records with damage type as “wind damage” for Hurricanes Maria and Michael. For Hurricane Laura, wind-induced damage cannot be isolated directly from the available damage records, so we excluded surge-dominated areas and locations with insufficient assessment coverage to reduce the influence of non-wind damage and incomplete observations. For Hurricane Ida, records associated with non-zero flood depth were excluded to reduce potential contamination from flood-related damage, and observations with unknown final damage determinations were also removed.

Building exposure was derived from the USA Structures dataset, a U.S. nationwide building-footprint database developed by Oak Ridge National Laboratory in partnership with FEMA [54]. FEMA damage records were spatially matched to the corresponding building footprints in USA Structures. Further the building-level damage observations were aggregated to H3 resolution 7 (H3-L7) cells. H3 is a hierarchical hexagonal geospatial indexing system, and resolution 7 corresponds to cells with an average area of approximately 5 $km^2$ [55]. This provides a consistent spatial unit for aligning damage observations and pre-event predictors across hurricanes and supports consistent cross-event comparison and modeling. Within each H3-L7 cell, observed severe damage was represented by the number of matched buildings classified as destroyed (DES), while building exposure was represented by the total number of USA Structures buildings. Then the cell-level severe-damage rate was calculated as the ratio of destroyed buildings to the total number of exposed buildings within each cell.

To define a common analytical support across hurricanes, two inclusion criteria were applied to the H3-L7 cells. First, cells with wind speeds below 35 m/s were excluded to restrict the analysis to areas experiencing substantial hurricane wind exposure. Second, cells containing fewer than 40 exposed buildings were excluded to reduce the instability of damage rates based on very small building populations. The same criteria were applied to all four hurricanes.

### 3.2.2. Pre-landfall predictive variables

The predictors used in the framework consist of hurricane wind hazard, building-stock information, and local contextual characteristics. Hurricane wind hazard was derived from NIST–ARA wind-field products developed by the National Institute of Standards and Technology (NIST) in collaboration with Applied Research Associates (ARA) [56, 57]. These products provide estimates of peak 3-s gust wind speed at 10 m height under open-terrain conditions [58]. Wind speeds were converted from miles per hour to meters per second (m/s). Each building was assigned the wind speed of the nearest wind-field grid point, and the maximum value among buildings within each H3-L7 cell was used as the cell-level wind intensity. The reconstructed wind fields are used in this study to provide a consistent representation of hurricane wind hazard across the four historical events. In operational settings, pre-landfall forecast wind fields can be used to provide the corresponding hazard input.

Building-stock information describes characteristics of the local building inventory. A proxy for local building-use composition was derived from the USA Structures occupancy classification using the share of buildings classified as educational occupancy [54]. Housing age and type were derived from American Community Survey (ACS) 5-year estimates [59], including the share of housing units built before 1980 and the share of housing units classified as mobile homes. Building-height characteristics were derived from GlobalBuildingAtlas dataset [60] matched to USA Structures buildings. Two height-based variables were calculated: the share of intermediate-height buildings (between 4 and 7 meters) and the share of very-low-height buildings (below 2 meters). ACS variables were transferred to the H3-L7 grid using building-weighted interpolation, while the building-height variables were aggregated from matched building records within each cell.

Local contextual characteristics were included to capture spatial information that is not fully represented by cell-level wind intensity or building-stock characteristics. Coastal proximity was represented by the distance from each H3-L7 cell to the nearest coastline using the Natural Earth 10 m coastline dataset [61], providing a measure of geographic setting that helps distinguish locations with different exposure environments. In addition, we introduced a spatial-support continuity measure to represent whether a cell is located within a spatially continuous portion of the hurricane impact footprint or near its boundary. This information can help differentiate cells with similar local wind intensities but different surrounding hazard contexts. The measure was defined as the number of first-order neighboring H3-L7 cells that satisfied the same wind-speed and building-exposure criteria, ranging from 0 to 6. Larger values indicate that a cell is more spatially embedded within the modeled hurricane impact area.

The final absolute head uses five predictors: educational-occupancy share, pre-1980 housing share, intermediate-height building share, very-low-height building share, and local spatial-support continuity. The ranking head uses the same five predictors and additionally includes mobile-home share and distance to the coast.

### 3.3. Shared wind-damage physics backbone

The shared physics backbone represents the baseline relationship between hurricane wind intensity and severe building damage using a lognormal wind–damage function:

$$p_{wind}(V_g) = \Phi(\frac{\ln(V_g/\theta)}{\beta}) \qquad \text{Eq (1)}$$

where $p_{wind}(V_g)$ represents the baseline probability of severe damage associated with wind intensity $V_g$, and $\Phi(\cdot)$ denotes the standard normal cumulative distribution function. The parameters $\theta$ and $\beta$ jointly determine the shape of the wind-damage relationship over the observed wind range. They are used as statistical parameters of the wind-damage curve and are not interpreted individually as physical failure thresholds. The backbone is fitted to the pooled Maria, Michael, and Laura observations using a grouped-binomial likelihood, in which the observed number of severely damaged buildings $n_g$ is modeled conditional on the exposed building stock $N_g$. Once estimated using data from the three hurricanes, these parameters remain fixed during downstream development of both prediction heads.

The backbone provides a common cross-event representation for the wind-driven component of severe building damage. It captures the general increase in damage tendency with increasing wind intensity, while building-stock and local contextual information are used to account for spatial variation not represented by wind alone. The two prediction heads use this shared reference in different forms. For absolute damage estimation, the baseline probability is transformed to the logit scale and used as the reference from which contextual deviations are learned. For spatial prioritization, the same backbone output is standardized within each hurricane and used as a reference for relative severity ordering. This design allows both tasks to share the same underlying wind-damage structure while retaining separate statistical objectives.

### 3.4. Physics-informed absolute damage head

The absolute head estimates the magnitude of severe building damage across the affected region. It uses the physical wind-damage probability as a fixed baseline and learns contextual deviations on the log-odds scale:

$$logit\left(\hat{p}_g\right) = logit\left[p_{wind}\left(V_g\right)\right] + g(X_g^{abs}) \qquad \text{Eq (2)}$$

where $\hat{p}_g$ is the predicted severe-damage probability for cell $g$, $p_{wind}(V_g)$ is the probability provided by the shared physics backbone, and $g(X_g^{abs})$ is a gradient-boosted tree model trained on the contextual feature set of the absolute head. In implementation, the physical logit is supplied to XGBoost as a fixed base margin. The tree ensemble models the remaining variation in damage probability after the shared wind–damage relationship has accounted for the common wind effect. Wind speed is excluded from the residual feature set for this reason.

The absolute head is trained using a grouped-binomial objective. For each cell, the observed number of severely damaged buildings $n_g$ is modeled conditional on the number of exposed buildings $N_g$:

$$n_g \sim Binomial(N_g, \hat{p}_g) \qquad \text{Eq (3)}$$

The corresponding negative log-likelihood is

$$\mathcal{L}_{abs} = -\sum_g [\, n_g log\hat{p}_g + (N_g - n_g)\log(1 - \hat{p}_g)] \qquad \text{Eq (4)}$$

This formulation preserves the amount of statistical support underlying each observed damage rate. Two cells may have identical values of $n_g/N_g$, but the cell containing more exposed structures provides stronger evidence about the underlying damage probability. Treating the observations as grouped binomial outcomes retains this distinction in model training. The trained absolute head produces two outputs: the estimated probability of severe damage $\hat{p}_g$ and the expected number of severely damaged buildings $\hat{n}_g = N_g\hat{p}_g$. Cell-level expected counts can subsequently be aggregated across the hurricane footprint to estimate the regional damage burden.

The final residual learner uses XGBoost with a maximum tree depth of 2, minimum child weight of 5, learning rate of 0.05, and 200 boosting rounds. Both row and column subsampling are set to 0.8, with an $L_2$ regularization coefficient of 1 and no $L_1$ penalty. Final predictions are ensembled across five random seeds by averaging the raw prediction margins before applying the inverse-logit transformation.

### 3.5. Physics-informed relative-severity ranking head

The ranking head addresses the second operational objective: identifying the locations that should receive greater priority within a hurricane event. Within each hurricane, observed damage rates are used to define the severity order of cells, and the model is trained to assign higher scores to cells with higher observed damage rates. The ranking score $S_g$ combines the relative ordering implied by the shared wind–damage backbone with a task-specific contextual adjustment:

$$S_g = 0.5\hat{z}_g^{phys} + f_\phi(X_g^{rank}) \qquad \text{Eq (5)}$$

where $\hat{z}_g^{phys}$ is derived from the shared wind-damage backbone and $f_\phi(X_g^{rank})$ is learned using the ranking-specific feature set. The physical component provides the baseline ordering associated with wind intensity, while the contextual learner adjusts this ordering according to building-stock and local contextual information.

Training is based on pairwise comparisons within each hurricane. For two cells $i$ and $j$, an observed difference in damage rate defines the desired ordering: if $r_i > r_j$, the model is encouraged to assign $s_i > s_j$. The corresponding pairwise probability is modeled through the score difference

$$P(i \succ j) = \sigma(s_i - s_j) \qquad \text{Eq (6)}$$

where $\sigma(s_i - s_j)$ denotes the logistic function. This formulation directly optimizes relative severity ordering and does not require the ranking score to represent a calibrated damage probability.

The pair-construction procedure places greater emphasis on the upper portion of the ranking, where ordering errors are most consequential for operational prioritization. At each boosting iteration, cells are sorted according to their current scores and the top 32 cells are used as anchors for pair construction. Each anchor is compared with cells having a different observed damage rate, and duplicate unordered pairs are removed. Pairs with similar current scores receive additional emphasis through the score-gap factor

$$\Delta_{ij} = \frac{1}{|s_i - s_j| + 0.01} \qquad \text{Eq (7)}$$

This term gives larger weight to comparisons that remain difficult to separate under the current model, used as a ranking emphasis factor. Because observed damage rates are estimated from different numbers of exposed buildings, their statistical reliability also varies across cells. To account for this difference, the ranking head incorporates a mild confidence adjustment based on the observed counts. For each cell, the underlying damage probability is represented using a Jeffreys posterior (Eq (8)).

$$p_g|n_g, N_g \sim Beta(n_g + \frac{1}{2}, N_g - n_g + \frac{1}{2}) \qquad \text{Eq (8)}$$

For each pair, the posterior probability $q_{ij} = P(p_i > P_j|observations)$ is converted to a confidence score $u_{ij} = 2|q_{ij} - 0.5|$. Pair weights are then defined as

$$w_{ij}^{(\gamma)} = (1 - \gamma) + \gamma u_{ij} \qquad \text{Eq (9)}$$

The final pairwise loss combines the observed ordering, the score-gap emphasis, and the observation-confidence term:

$$L_{ij} = w_{ij}^{(\gamma)} \Delta_{ij} \log[1 + \exp\left(-y_{ij}\left(s_i - s_j\right)\right)] \qquad \text{Eq (10)}$$

where $y_{ij}$ denotes the observed direction of the pair. Query-level normalization is applied to reduce the influence of differences in event size. The final ranking head uses shallow XGBoost trees with a maximum depth of 1, minimum child weight of 10, learning rate of 0.05, and 200 boosting rounds. Row and column subsampling are both set to 0.8, with $L_2 = 1$ and $L_1 = 0$. The final configuration uses the seven-variable ranking feature set, a physics coefficient of 0.5, top-32 anchor construction.

# 4. Results

## 4.1. Model development and configuration selection

The proposed framework was first developed using Hurricanes Maria, Michael, and Laura. In the model development phase, the two prediction heads use validation strategies aligned with their respective objectives. The absolute head is developed using five-fold spatial cross-validation based on special blocks, with each fold containing observations from all three development hurricanes. This evaluates probability estimation in spatial regions excluded from model fitting. The ranking head is developed using event-wise cross-validation, in which the ranking learner is trained on two hurricanes and evaluated on the third. Once model development is complete, all model choices are fixed before the final models are applied to Hurricane Ida.

### 4.1.1. Model selection of the absolute head

Three candidate models were compared for absolute damage estimation. Pure XGBoost directly learns damage probability from wind speed and contextual predictors. Monotonic-wind XGBoost uses the same input structure but constrains the effect of wind speed to increase monotonically. The physics-informed absolute head uses the shared wind–damage relationship as the baseline and learns contextual residual adjustments around this baseline. The three models showed progressively lower grouped-binomial deviance under five-fold spatial cross validation (Table 1). Pure XGBoost achieved a mean deviance of 4.4369 per cell. The monotonic-wind constraint reduced the deviance slightly to 4.3891, while the physics-informed absolute head further reduced it to 4.2421. The difference between the pure and monotonic machine-learning models was modest, indicating that enforcing wind monotonicity provided some improvement in probability estimation. The physics-informed residual formulation further reduced the deviance and achieved the best spatial cross-validation performance among the three models. These results support combining the shared wind–damage baseline with contextual residual learning in the final absolute head.

Table 1. Candidate model performance for absolute damage estimation

| Model | Mean grouped-binomial deviance per cell |
| --- | --- |
| Pure XGBoost | 4.4369 |
| Monotonic-wind XGBoost | 4.3891 |
| Physics-informed absolute head | 4.2421 |

#### 4.1.2. Selection of confidence weighting for the ranking head

A key component of the ranking head is the observation-confidence weight applied to pairwise comparisons. This weighting accounts for differences in the reliability of observed damage rates arising from variation in building exposure across cells. The weighting strength is controlled by $\gamma$, which was selected using event-wise cross-validation across the three development hurricanes. Five values of $\gamma$ were evaluated (Table 2). We used normalized discounted cumulative gain over the top 20% of ranked cells (NDCG@20%) as the primary ranking metric. This metric evaluates how effectively cells with higher observed damage severity are placed near the top of the predicted priority ranking. Without confidence weighting ($\gamma = 0$), the equal-event mean NDCG@20% was 0.4922. Mild weighting ($\gamma = 0.25$) increased the mean to 0.5200, the highest value among the tested settings. Stronger weighting did not achieve consistent additional improvement across events. Thus, $\gamma = 0.25$ was retained for the subsequent development of the ranking head.

Table 2 Ranking performance under different confidence-weighting settings

| $\gamma$ | Maria | Michael | Laura | Equal-event mean |
| --- | --- | --- | --- | --- |
| 0.00 | 0.2283 | 0.7035 | 0.5449 | 0.4922 |
| 0.25 | 0.2289 | 0.7861 | 0.5451 | 0.5200 |
| 0.50 | 0.2253 | 0.7942 | 0.5009 | 0.5068 |
| 0.75 | 0.2251 | 0.7915 | 0.4996 | 0.5054 |
| 1.00 | 0.2232 | 0.7906 | 0.4995 | 0.5044 |

#### 4.1.3. Contextual refinement of the ranking head

After fixing the confidence-weighting parameter, we further examined whether additional geographic context could improve cross-hurricane severity ranking. Coast distance was evaluated as a simple geographic-context variable. Result show that including coast distance increased the equal-event mean NDCG@20% from 0.5200 to 0.5393. The improvement was observed for all three held-out hurricanes, with NDCG@20% increasing by 0.0081 for Maria, 0.0114 for Michael, and 0.0382 for Laura. The consistent improvement across the hurricane events indicates that coast distance contributes useful information for cross-hurricane severity ranking. Thus, it was included in the final ranking head.

## 4.2. Absolute damage prediction on Hurricane Ida

Hurricane Ida provides the independent evaluation of absolute damage estimation. Four model configurations are compared: the wind-damage physics model alone, pure XGBoost, monotonic-wind XGBoost, and the physics-informed absolute head. This comparison examines whether the physics-informed absolute head provides additional predictive value beyond a physical baseline, unconstrained data-driven learning, and a data-driven model with an explicit monotonic wind constraint.

### 4.2.1. Overall absolute-damage prediction performance

Table 3 summarizes the performance of the four configurations on Hurricane Ida. The physics-only model produced a grouped-binomial deviance of 4.0137 per cell. Pure XGBoost reduced the deviance to 3.4693, and monotonic-wind XGBoost further reduced it to 3.3767. The physics-informed absolute head achieved the lowest deviance of 2.9004 per cell, corresponding to reductions of 27.7% relative to the physics-only model, 16.4% relative to pure XGBoost, and 14.1% relative to monotonic-wind XGBoost. This result indicates that the physics-informed absolute head provided more accurate severe-damage estimates across Hurricane Ida’s affected region.

Table 3. Absolute damage prediction performance on Hurricane Ida

| Model | Deviance per cell | Predicted/ Observed | Calibration intercept | Calibration slope |
| --- | --- | --- | --- | --- |
| Physics only | 4.0137 | 0.965 | 8.3800 | 2.4143 |
| Pure XGBoost | 3.4693 | 1.122 | 4.9251 | 1.9009 |
| Monotonic-wind XGBoost | 3.3767 | 1.090 | 4.7019 | 1.8560 |
| Physics-informed absolute head | 2.9004 | 1.114 | 0.6961 | 1.1529 |

Since the absolute head provides probabilistic damage estimates, we further assessed whether the predicted probabilities matched the observed severe-damage frequencies. Probability calibration provides a measure of how closely predicted probabilities correspond to observed frequencies. Calibration was evaluated using grouped-binomial logistic recalibration. The calibration intercept indicates whether the model systematically overestimate or underestimates the overall level of damage probability, while the calibration slope reflects whether the variation in predicted probabilities across cells is appropriately scaled. Ideal calibration corresponds to an intercept of 0 and a slope of 1. As shown in Table 3, the physics-only model showed substantial deviation from ideal calibration, with an intercept of 8.3800 and a slope of 2.4143. Pure XGBoost improved these values to 4.9251 and 1.9009, while monotonic-wind XGBoost further improved them to 4.7019 and 1.8560. The physics-informed Absolute Head achieved an intercept of 0.6961 and a slope of 1.1529, both substantially closer to the ideal values. The results indicate that the physics-informed absolute head produced probability estimates with a more appropriate overall risk level and a more realistic variation across cells, providing a more reliable probabilistic basis for estimating the expected number of severely damaged buildings. At the event scale, the physics-informed absolute head predicted approximately 1,408 severely damaged buildings compared with 1,264 observed, corresponding to a predicted-to-observed ratio of 1.114 and indicating a reasonable estimate of the total damage magnitude. Although the physics-only model achieved a predicted-to-observed ratio closer to 1, its higher deviance and poorer calibration indicate that the close match in total damage masked larger errors in the spatial distribution of predicted damage probabilities.

### 4.2.2. Prediction error analysis across wind regimes

Regional damage estimates may exhibit systematic errors across different wind regimes even when the overall predicted damage magnitude is reasonable. Therefore, we examined prediction errors across wind-speed ranges to evaluate how model performance changed with wind intensity. As shown in Figure 3a, the observed severe-damage rate remained relatively low below 45 m/s, and increased substantially at higher wind intensities. The three baseline models (physics-only, pure XGBoost, Monotonic-wind XGBoost) generally overpredicted severe damage below 45 m/s and underpredicted it at wind speeds above 50 m/s. In comparison, the physics-informed absolute head followed the observed wind–damage pattern more closely across both regimes. These error patterns are further quantified by aggregating prediction errors over the lower-wind and higher-wind regimes respectively. As shown in Figure 3b, the three baseline models overpredicted severe damage by 288–376 buildings across the 35–45 m/s range, while the absolute head reduced the excess prediction to 157 buildings, corresponding to an approximately 50% reduction in overprediction. The lower-wind error pattern was largely attributable to the high concentration of exposed structures in this range, which accounted for 57.4% of total exposure but only 10.4% of observed DES buildings. Thus, severe damage was relatively uncommon across a large share of the building stock, so even modest overestimation of damage probability across individual cells produced a substantial excess in the aggregated damage count. The smaller error of the absolute head indicates that combining the shared wind–damage baseline with contextual residual learning better constrained damage probabilities in these exposure-dense lower-wind areas, reducing the accumulation of false damage estimates.

A different pattern emerged in the higher-wind regime, where the models tend to underpredict the damage. As shown in Figure 3c, the three baseline models underpredicted severe damage by 398–467 buildings at wind speeds above 50 m/s, while the absolute head reduced the underprediction to 140 buildings, representing an approximate 70% reduction. The higher-wind error pattern was associated with the strong concentration of observed damage in this range, which contained only 19.1% of total exposure but accounted for 74.5% of observed DES buildings. Thus, severe damage was highly concentrated within a relatively small portion of the exposed building stock, and failure to capture the sharp increase in damage probability at high wind speeds resulted in substantial underestimation of the aggregated damage count. The substantially smaller error of the absolute head suggests that the shared wind–damage backbone provided a useful structural constraint in this regime, preserving the strong increase in damage risk associated with higher wind intensity. Then the contextual residual component could adjust this baseline across cells without weakening the underlying wind-driven damage pattern. The reductions in both lower-wind overprediction and higher-wind underprediction indicate that the absolute head improved the error structure across wind regimes and provided a more reliable basis for estimating regional assessment and response needs.

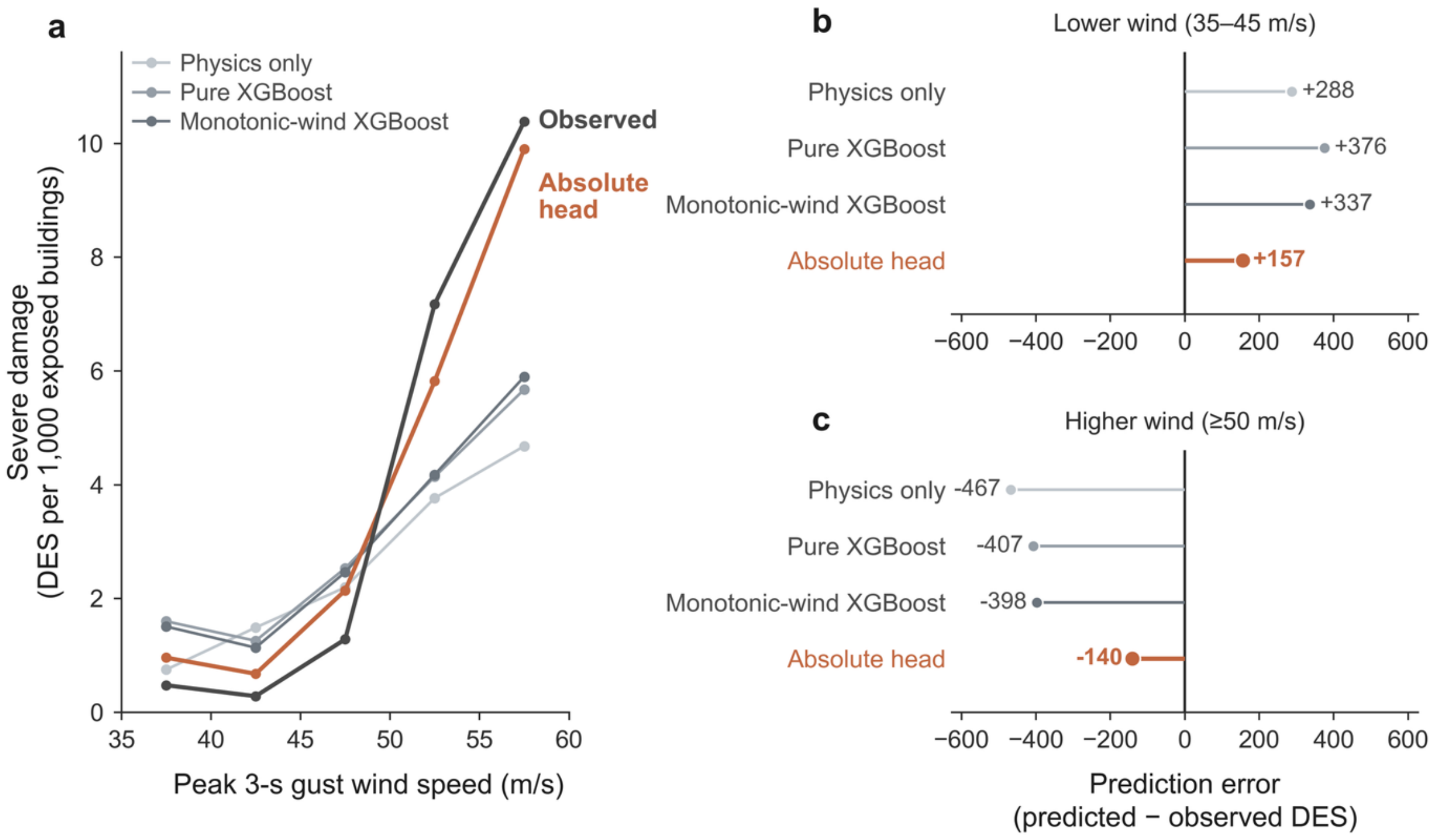

Figure 3. Severe-damage prediction performance across wind-speed regimes on Hurricane Ida. (a) Observed and predicted severe-damage rates across wind-speed bins. (b) Aggregate prediction errors in the lower-wind regime. (c) Aggregate prediction errors in the higher-wind regime.

## 4.3. Relative-severity ranking and spatial prioritization on Hurricane Ida

The second evaluation task focuses on whether the models can correctly prioritize the most severely affected locations within Hurricane Ida. In addition to the previously evaluated physics-only, pure XGBoost, and monotonic-wind XGBoost models, we also included the absolute head, whose cell-level predicted damage probabilities can be directly used to generate severity ranking. This comparison allows us to evaluate the effectiveness of the task-specific ranking formulation and its contribution to spatial prioritization under an unseen hurricane.

### 4.3.1. Relative-severity ranking performance

Relative-severity ranking addresses which locations should receive higher priority when post-landfall damage assessment resources are limited. We evaluated whether the models could place cells with higher observed severe-damage rates near the top of the predicted priority list. Ranking performance was measured using normalized discounted cumulative gain (NDCG), which gives greater weight to correctly prioritizing the most severely affected cells. Higher NDCG values indicate better ranking performance. Figure 4 compares the five models on Hurricane Ida across priority cutoffs ranging from 5% to 30% of the highest-ranked cells. The dedicated ranking head consistently achieved the highest NDCG across all evaluated cutoffs. At the primary cutoff of 20%, the physics-only model achieved an NDCG of 0.4147, followed by 0.4345 for pure XGBoost and 0.4478 for monotonic-wind XGBoost. The absolute head further increased the score to 0.4934, indicating that its improved absolute damage estimates also translated into better severity ordering. The ranking head achieved the highest score of 0.5679, representing a 15.1% improvement over the absolute head. These results demonstrate that the ranking head achieved the best relative-severity ranking performance among all models, with additional improvements even over the well-performing absolute head.

Further restricting the priority range revealed a stronger advantage of the ranking head over the other models. When the evaluation was restricted to the highest-ranked 10% of cells, the ranking head achieved an NDCG of 0.4714, substantially outperforming the physics-only (0.3145), pure XGBoost (0.2628), and monotonic-wind XGBoost (0.2721) models. Even compared with the absolute head, which achieved the highest NDCG (0.3541) among the four competing models, the ranking head delivered a further improvement of 33.1%. The larger improvement at the 10% cutoff indicates that the ranking head was particularly effective at distinguishing the most severely affected locations and placing them at the top of the priority. This advantage is essential during the early stages of post-landfall response, providing a stronger basis for deciding where to deploy limited damage assessment resources first.

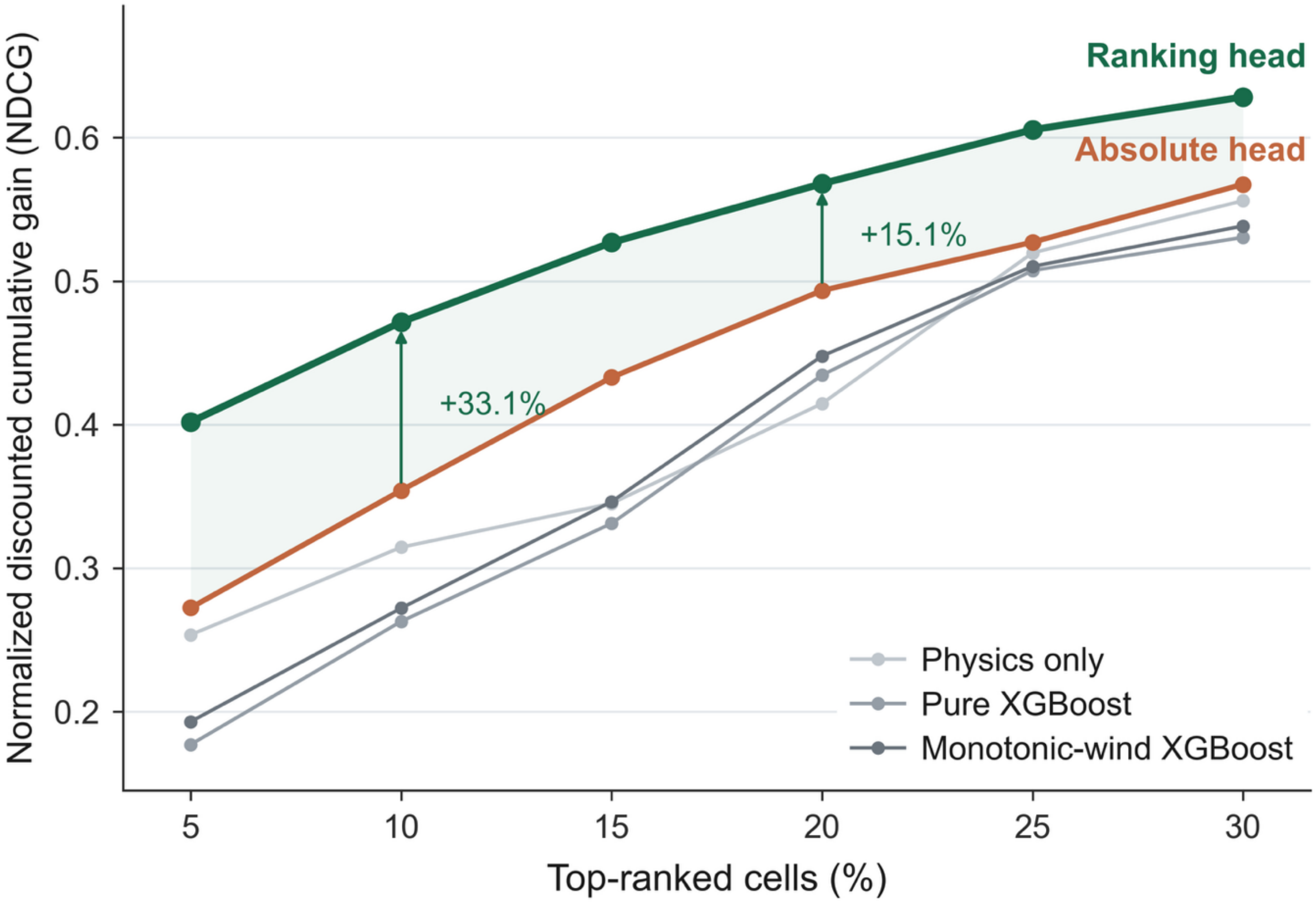

Figure 4. Relative-severity ranking performance across priority cutoffs on Hurricane Ida. Annotations indicate the relative improvements of the ranking head over the absolute head at the 10% and 20% cutoffs.

### 4.3.2. Spatial prioritization effectiveness

When damage assessment resources are limited, an important consideration is how much severe building damage can be covered by prioritizing only a small portion of the affected region. To evaluate this, we ranked the cells using each model’s predictions and calculated the percentage of observed DES buildings located within the highest-ranked 10% and 20% of cells. This measure directly reflects how much actual severe damage is captured within the selected priority areas, complementing the NDCG evaluation of relative-severity ordering.

As shown in Figure 5a, the ranking head captured 42.7% of all observed DES buildings within the highest-ranked 10% of cells, compared with 35.9% for physics only, 18.1% for pure XGBoost, 18.2% for monotonic-wind XGBoost, and 25.1% for the absolute head. This represents an improvement of 6.8–24.6 percentage points over the four competing models. When the priority range was expanded to the highest-ranked 20% of cells, the ranking head captured 63.0% of observed DES buildings, while the other models captured 45.6%–55.1%. The ranking head maintained the highest damage coverage at both priority cutoffs, demonstrating that its improved severity ordering translated into greater coverage of actual severe damage under the same spatial prioritization constraints. The spatial comparison further illustrates how these differences were distributed across the affected region (Figures 5b–f). Observed severe damage was concentrated in several clusters in the southern portion of the study area, including areas around Terrebonne and Lafourche and a damage corridor extending southeastward. The ranking head placed a larger share of the observed damage within these major concentrations into the highest-priority 10% of cells. In comparison, the other models assigned more of the observed damage in these areas to lower priority groups. This pattern indicates that the ranking head was more effective at identifying major concentrations of severe damage within a limited assessment footprint. These results demonstrate that the ranking head’s improved relative-severity ordering can support more effective spatial prioritization. By identifying locations likely to contain concentrated severe building damage before landfall, the ranking head provides a stronger basis for directing limited damage assessment resources during the early stages of post-landfall response.

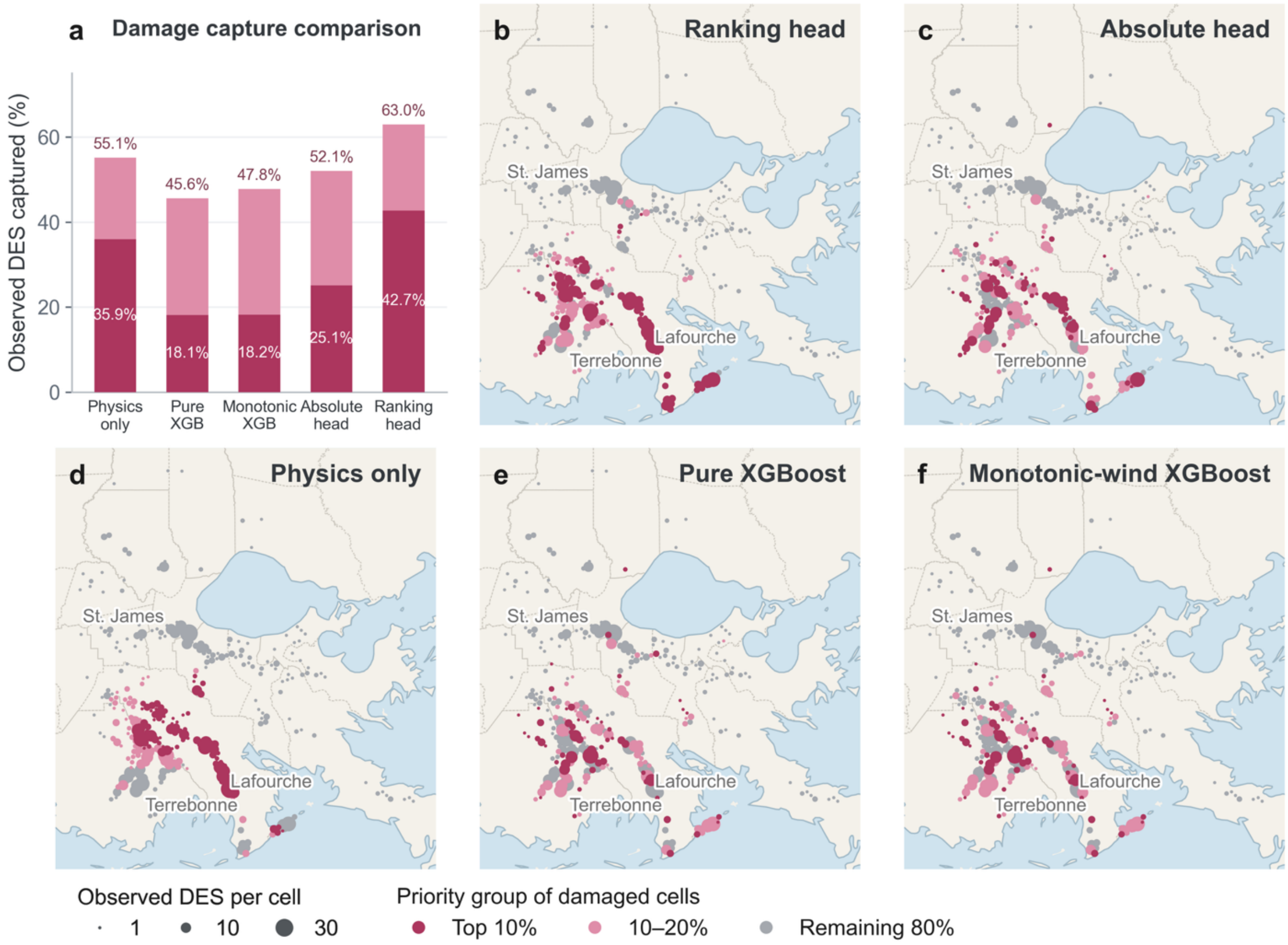

Figure 5. Severe-damage capture and spatial prioritization performance on Hurricane Ida. (a) Proportion of observed severely damaged (DES) buildings captured within the top 10% and 20% of ranked cells across five models. (b–f) Spatial distributions of predicted priority groups for the ranking head, absolute head, physics-only model, pure XGBoost, and monotonic-wind XGBoost, respectively. Circle sizes represent observed DES counts per cell.

# 5. Discussion and concluding remarks

## 5.1. Physics-guided structure for unseen-hurricane prediction

To address cross-event generalization and the distinct decision needs of damage estimation and spatial prioritization, this study proposes Wind2Damage, a physics-informed dual-task framework built on a shared wind–damage representation and task-specific learning objectives. The common physical backbone provides the basis for learning across hurricanes, while the two prediction heads convert this representation into absolute damage estimates and within-event spatial priorities. The evaluation on Hurricane Ida supports the effectiveness of this formulation in predicting damage from an unseen event.

A central challenge in hurricane damage prediction is that historical observations are available for a limited number of events, each occurring under a different combination of wind conditions, building characteristics, geographic settings, and damage-assessment processes. As a result, a purely data-driven model must infer both the general hazard–damage relationship and the local deviations from that relationship from a heterogeneous event sample. The shared wind–damage backbone reduces this burden by providing a common representation of how damage tendency varies with wind intensity. Its role is to establish a physically meaningful reference that can be carried across events while leaving local variation to be learned from observational data.

With this physical reference in place, the absolute head can focus on the spatial variation that remains unexplained by wind intensity alone. Building vulnerability and contextual conditions are learned as residual adjustments around the shared wind–damage relationship, narrowing the scope of what must be inferred from the historical events. This formulation is particularly useful when event samples are limited, because the data-driven component is not required to reconstruct the full damage process from observational data. On Hurricane Ida, the physics-only model retained the expected overall relationship between wind intensity and damage but could not fully account for the spatial heterogeneity in observed outcomes. The purely data-driven alternatives improved prediction, yet systematic errors remained across the wind field, with excessive damage predicted in lower-wind areas and insufficient damage predicted at higher wind intensities. Incorporating residual corrections around the physical baseline produced a better calibrated regional damage surface and substantially reduced both forms of wind-dependent error. The learned correction altered the regional damage response across the hurricane footprint, not simply the hurricane-wide damage total.

More broadly, these results point to a useful role for physics in cross-event disaster learning. Physical knowledge can define the part of the prediction problem expected to remain comparatively stable across events, while data-driven learning captures the heterogeneity associated with local vulnerability and environmental context. The value of the physics-informed formulation extends beyond introducing physically meaningful information as additional model inputs. It provides a way to organize cross-event learning around a transferable physical structure, while allowing the empirical component to adapt to the spatial variation that the shared relationship alone cannot explain.

## 5.2. Decision-specific learning for damage estimation and spatial prioritization

Hurricane damage prediction ultimately serves two related but different operational questions: how much damage should be expected across the affected region, and where should limited assessment and response capacity be directed first. These questions arise from the same underlying damage process, yet they place different demands on the predictive output. Absolute damage estimation requires reliable cell-level probabilities, calibration, and fidelity in expected damage magnitude, since these quantities determine the estimated scale of regional impacts. Spatial prioritization depends on the relative severity of locations within the event, with greater importance placed on distinguishing the most severely affected areas near the top of the priority list. These different prediction requirements are reflected in the performance of the two heads on Hurricane Ida. The absolute head achieved the strongest absolute damage performance and its predicted probabilities also contained useful information for ranking locations by severity. Although the absolute head already captured meaningful differences in relative severity, explicitly optimizing for within-event ranking produced a stronger prioritization of the most affected locations. Normalized discounted cumulative gain increased from 0.4934 to 0.5679 over the top 20% of cells and from 0.3541 to 0.4714 over the top 10%. These gains show that improving absolute probability estimation does not automatically recover the ordering that is most useful for spatial prioritization. Directly learning relative severity provides additional discrimination among locations that may have similar predicted damage probabilities but different positions in the event-wide severity structure.

The greater improvement at the top 10% cutoff is especially important for prioritizing areas under limited assessment and response capacity. When only a small fraction of the hurricane footprint can receive immediate attention, performance near the top of the ranking becomes more consequential than elsewhere. The stronger gain within the top 10% indicates that the ranking-specific objective is particularly effective at separating the most severely affected areas from the rest of the event footprint. This behavior is consistent with the intended use of the ranking head, which concentrates predictive capacity on the relative distinctions that matter most under limited assessment and early-response capacity.

## 5.3. Operational implications for pre-landfall damage assessment and planning

The two prediction tasks correspond to different stages of pre-landfall planning. The absolute head provides estimates of severe-damage probability and expected damage counts at the spatial-cell level. These estimates can be aggregated to neighborhoods, response zones, or counties, providing an early indication of the scale of damage that may need to be assessed after landfall. Such information can support preliminary impact estimation, anticipated assessment workload, staffing preparation, and broader planning for the scale of response activities.

The ranking head addresses a complementary constraint. Assessment and early-response capacity is typically insufficient to cover the entire affected area immediately, making the location of initial deployment as important as the overall scale of expected impacts. On Hurricane Ida, the highest-ranked 10% of cells contained 42.7% of the observed severely damaged buildings, and expanding the priority area to 20% captured 63.0%. This concentration of observed damage within a relatively small portion of the hurricane footprint illustrates how the ranking head can support reconnaissance planning, initial field verification, and damage-assessment deployment when spatial coverage is limited.

For these outputs to support pre-landfall planning, they must be generated from information that is readily available and scalable across the affected region. The framework relies on forecast or estimated wind fields, a limited set of pre-event vulnerability and contextual variables that can be assembled over large geographic areas. These inputs can be combined to produce regional expected-damage estimates through the absolute head and an event-specific priority ordering through the ranking head, with both outputs incorporated into a common geospatial decision-support environment and updated as hazard information evolves. The framework maintains a relatively low deployment burden in terms of data acquisition and computation, without requiring intense field damage surveys, complete building-level structural inventories, or high-fidelity simulation. This makes the approach suitable for regional hurricane preparedness, where large affected areas, short decision windows, and incomplete building information often constrain early damage assessment.

## 5.4. Limitations and concluding remarks

This study has limitations, which also provide directions for future research. First, the framework was developed using three historical hurricanes and evaluated on one independent event. Expanding the event set would allow its transferability to be examined across a wider range of storm intensities, geographic settings, and building stocks, and would provide a stronger basis for assessing the stability of the learned relationships under different hurricane conditions. Second, FEMA damage observations may vary across events in assessment coverage and observation conditions, which are not explicitly modeled in the current formulation. Future work could incorporate multiple damage-assessment sources, characterize observation uncertainty more systematically, and examine whether accounting for differences in assessment processes further improves cross-event learning. Third, the present study primarily addresses wind-induced building damage using hurricane events and data from the United States. Its applicability to regions with different construction practices, building codes, vulnerability patterns, and data environments therefore remains to be tested. Future studies could evaluate the framework in other geographic contexts and examine the extent to which the shared wind–damage representation and task-specific learners require recalibration or adaptation across regions. Finally, the framework relies on a limited set of pre-event variables to maintain regional scalability. As more consistent structural information becomes available, future research could assess the incremental value of attributes such as roof characteristics, construction code, building height, and retrofit status, while examining whether these additions improve local discrimination without substantially increasing deployment requirements.

## Data Availability

The datasets used in this paper are publicly accessible and cited in this paper.

## Code Availability

The code that supports the findings of this study is available from the corresponding author upon request.

## Acknowledgements

This work was supported by the National Science Foundation under Grant CMMI-1846069 (CAREER). Any opinions, findings, conclusions, or recommendations expressed in this research are those of the authors and do not necessarily reflect the views of the National Science Foundation.

## Competing Interests

The authors declare no competing interests.